\documentclass[11pt,onecolumn]{cleantechnicalreport}
\usepackage{hybridfrontmatter}
\usepackage{xurl}
\usepackage{placeins}
\usepackage{longtable}
\usepackage{needspace}
\usepackage{float}
\usepackage{flafter}
\titleformat{name=\paragraph,numberless}[runin]{\normalfont\bfseries}{}{0pt}{#1}
\titlespacing*{name=\paragraph,numberless}{0pt}{0pt}{0.6em}
\newcommand{\ReportProseSpacing}{\setlength{\parfillskip}{0pt plus 1fil}\setlength{\emergencystretch}{3em}}

\colorlet{ReportTheme}{black}
\definecolor{ReportAccent}{HTML}{7350B7}
\definecolor{ReportAbstractBackground}{HTML}{F2F2F2}
\definecolor{ReportAbstractBorder}{HTML}{D9D9D9}
\hypersetup{allcolors=ReportAccent}

\title{Causilo 1.5 Technical Report}
\author{}

\makeatletter
\renewcommand{\report@rightlogo}{{\footerfont\itshape Released 2026-11-25}}
\makeatother

\begin{abstract}
\ReportProseSpacing
We introduce Causilo 1.5, an open-weight tabular foundation model that sets a new state of the art across ten benchmarks spanning general tabular, multimodal, and scientific prediction. It reaches 2,037 Elo on TabArena and 1,455 on BeyondArena. Shared cell processing and repeated exchanges with row summaries preserve column-order invariance with attention linear in feature count. Pretrained entirely on synthetic tables, the same classifier (275M) and regressor (277M) transfer without fine-tuning and lead in 18 of 21 text and image encoder settings. From a single estimator to the full ensemble, Causilo 1.5 advances the accuracy--runtime frontier.
\end{abstract}

\titlespacing*{\section}{0pt}{9pt plus 1pt minus 1pt}{3pt}
\titlespacing*{\subsection}{0pt}{7pt plus 1pt minus 1pt}{2pt}
\titlespacing*{\subsubsection}{0pt}{6pt plus 1pt minus 1pt}{2pt}
\usepackage{wrapfig}
\titleformat{\section}{\fontsize{14}{17}\selectfont\bfseries\headingfont}{\thesection.}{0.5em}{#1}
\titleformat{name=\section,numberless}{\fontsize{14}{17}\selectfont\bfseries\headingfont}{}{0em}{#1}
\begin{document}
\raggedbottom
\setcounter{topnumber}{3}
\setcounter{totalnumber}{3}
\setcounter{bottomnumber}{1}
\renewcommand{\topfraction}{.94}
\renewcommand{\bottomfraction}{.8}
\renewcommand{\textfraction}{.05}
\clubpenalty=10000
\widowpenalty=10000
\setlength{\parskip}{0pt}
\setlength{\textfloatsep}{10pt plus 1pt minus 1pt}
\setlength{\intextsep}{6pt plus 1pt minus 1pt}
\setlength{\floatsep}{14pt plus 2pt minus 2pt}
\captionsetup{skip=4pt}
\renewcommand{\floatpagefraction}{.78}
\makeatletter
\setlength{\@fptop}{0pt}
\setlength{\@fpsep}{10pt plus 1pt}
\setlength{\@fpbot}{0pt plus 1fil}
\makeatother
\let\ReportOriginalAbstract\abscontent
\renewcommand{\abscontent}{%
  \vspace{-5mm}%
  \noindent\makebox[\linewidth][c]{\includegraphics[height=4.7mm]{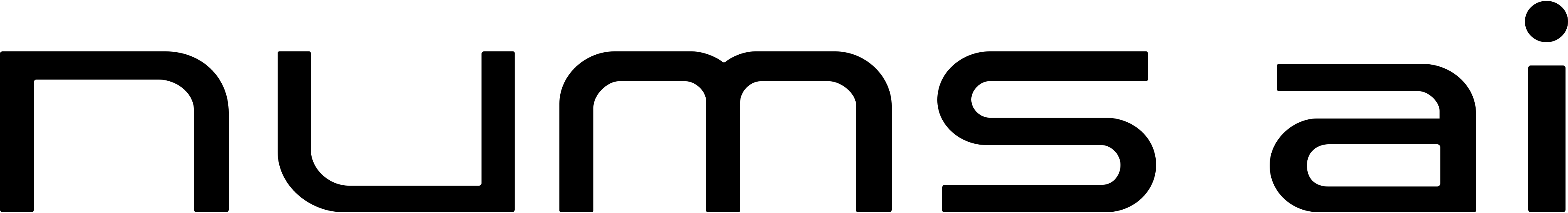}}\par
  \vspace{7.3mm}%
  \begingroup\fontsize{9}{11}\selectfont
  \noindent\makebox[\linewidth][c]{\raisebox{-0.06em}{\scalebox{1.25}{\faGithub}}\hspace{0.8em}\url{https://github.com/nums-ai/causilo}}\par
  \vspace{0.25em}%
  \noindent\makebox[\linewidth][c]{\raisebox{-0.34em}{\includegraphics[height=1.8em]{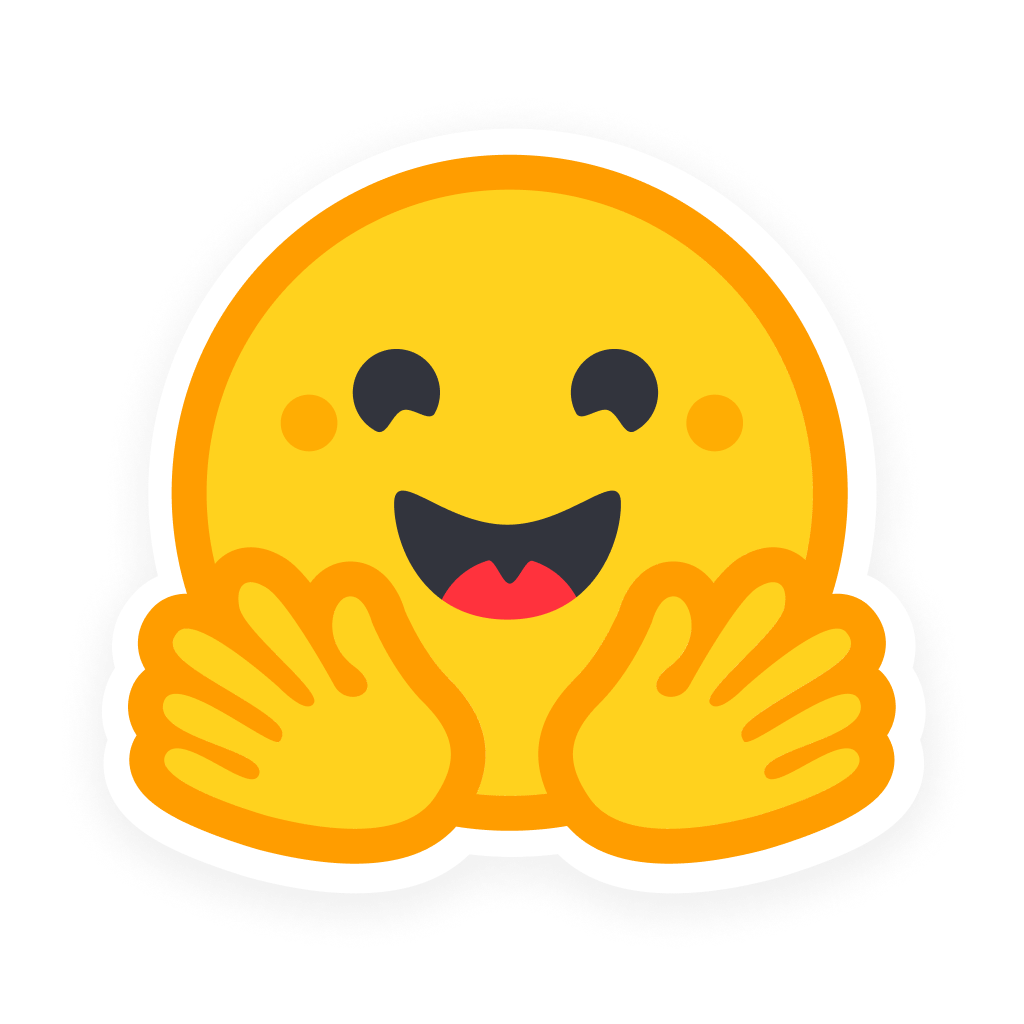}}\hspace{0.8em}\url{https://huggingface.co/nums-ai/causilo-1.5}}\par
  \endgroup\vspace{4mm}%
  \ReportOriginalAbstract
}
\maketitle

\vspace{-21pt}
\begin{center}
  \includegraphics[width=\linewidth]{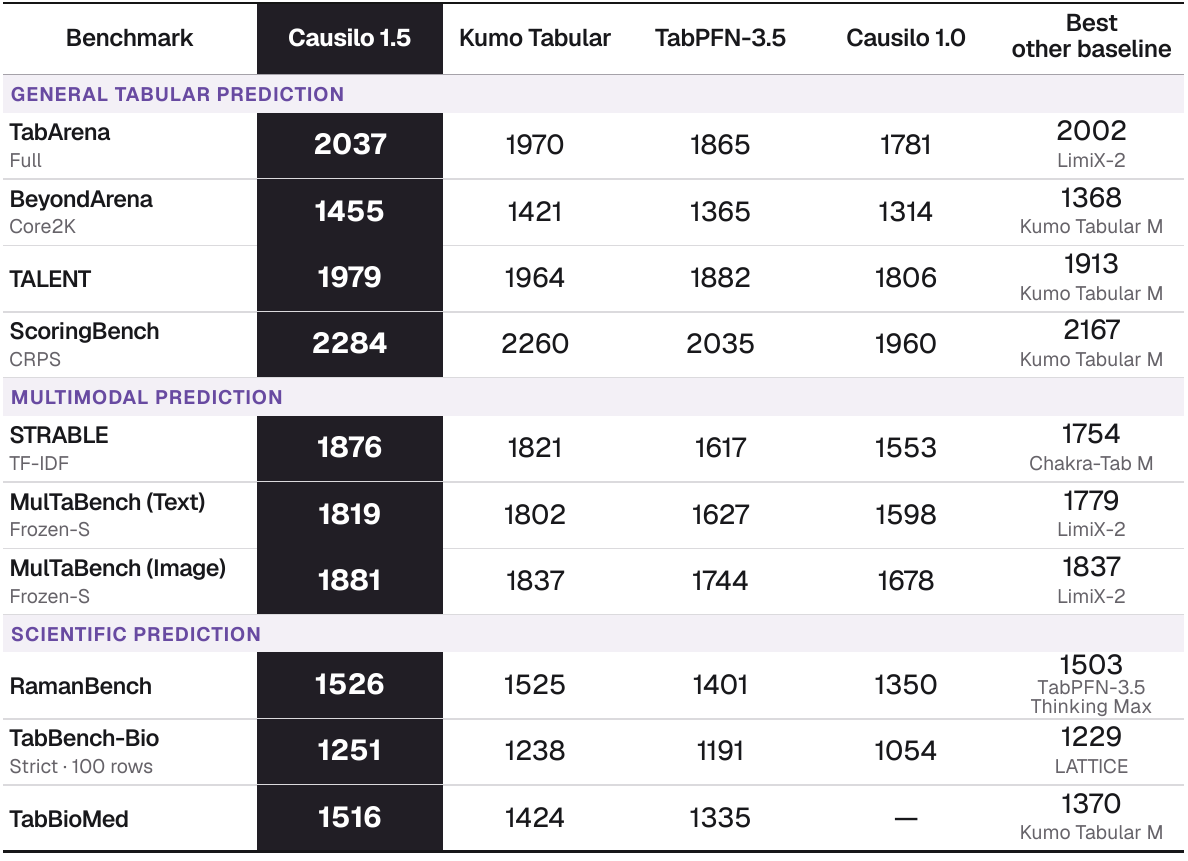}
\end{center}

\begingroup
\ReportProseSpacing
\section{Introduction}
We introduce \textbf{Causilo 1.5}, a new flagship tabular foundation model (TFM) from Nums AI. Its classification and regression models contain 275 million and 277 million parameters, respectively, roughly 7.7 times as many as Causilo 1.0~\cite{cho2026causilo}. Causilo 1.5 ranks first on TabArena~\cite{erickson2026tabarena} at 2,037 Elo, 35 points ahead of LimiX-2~\cite{zhang2026limix2contextualmechanismnetwork} and 67 ahead of Kumo Tabular~\cite{qu2026kumotabular}. It also ranks first on BeyondArena~\cite{purucker2026beyond} at 1,455 Elo, ahead of Kumo Tabular at 1,421 across 142 datasets.

TFMs pretrain on diverse synthetic tasks and predict query targets from labeled contexts without updating their weights. Since TabPFN~\cite{hollmann2022tabpfn}, they have progressed from small classification tasks to regression and larger, heterogeneous tables~\cite{hollmann2025accurate}, with leading models now surpassing tuned tree ensembles and conventional neural networks on standard tabular benchmarks~\cite{erickson2026tabarena, purucker2026beyond}.

The architectures of existing TFMs differ in when they compress cell representations into row embeddings. TabPFN-2.5~\cite{grinsztajn2025tabpfn} and LimiX-2~\cite{zhang2026limix2contextualmechanismnetwork} retain cells across feature- and sample-axis attention, while TabICL families~\cite{qu2025tabicl, qu2026tabiclv2} and subsequent column-then-row models~\cite{qu2026kumotabular, grinsztajn2026tabpfn3, priorlabs2026tabpfn35,  angebault2026seldon, team2026xiaomi, cheng2026tababax} compress them before in-context prediction. This makes subsequent sample-axis attention independent of feature count but prevents further cell-level refinement. Our first model, Causilo 1.0, placed a row-refinement module between two stacks of three column layers, allowing cells to exchange information across features and revisit the labeled context before a separate module compressed each row.

Causilo 1.5 pairs each column update with a row update and repeats the pair across eight blocks. In the first seven blocks, four summary tokens per row gather information across features and pass it back to the cells, so the next column update reads the labeled context in light of the other features in the row. In the eighth block, the same summaries gather the final cell representations and are concatenated into the row embedding. We also double the cell width from 128 to 256 and deepen the in-context Transformer from 12 to 24 layers when compared to Causilo 1.0.

Using a fixed number of row summaries keeps attention within each row linear in the number of features, as in Causilo 1.0. However, Causilo 1.5 now encodes each cell individually, applies the same update to every column, and uses no column-position embeddings. Reordering the context and query columns together therefore changes only the order of the cell tokens seen by each summary. 

Pretrained entirely on synthetic tables, Causilo 1.5 achieves the highest Elo in all ten benchmark comparisons across general tabular, multimodal, and scientific prediction.
\begingroup
\settowidth{\leftmargini}{\labelitemi}
\addtolength{\leftmargini}{\labelsep}
\begin{itemize}
\setlength{\itemsep}{0.35\baselineskip}
\item \textbf{General tabular prediction.} Causilo 1.5 leads on TabArena~\cite{erickson2026tabarena}, BeyondArena~\cite{purucker2026beyond}, TALENT~\cite{liu2025talent}, and ScoringBench~\cite{landsgesell2026scoringbench}. These benchmarks cover classification, point regression, and probabilistic regression across diverse real-world datasets. On ScoringBench, it reaches 2,284 Elo under the continuous ranked probability score (CRPS), extending its predictive advantage to the full conditional distribution of regression targets.
\item \textbf{Multimodal prediction.} We evaluate Causilo 1.5 across 21 text and image encoder settings on STRABLE~\cite{blayer2026strablebenchmarkingtabularmachine} and MulTaBench~\cite{arazi2026multabench}. For text, the settings range from sparse TF-IDF features to frozen and task-adapted embeddings. Causilo 1.5 ranks first against external predictors in 12 of 15 text settings and 6 of six image settings.
\item \textbf{Scientific prediction.} Causilo 1.5 ranks first on RamanBench~\cite{koddenbrock2026ramanbench}, TabBench-Bio~\cite{kreuer2026tabbenchbio}, and TabBioMed~\cite{tabbiomed2026}. On TabBench-Bio, our evaluation yields 1,251 Elo across 44 biomedical targets with only 100 labeled rows per split and up to 10,000 features.
\end{itemize}
\endgroup

\section{Pretraining Data and Training}
\label{sec:pretraining}

\begin{figure}[t]
  \centering
  \includegraphics[width=.96\linewidth]{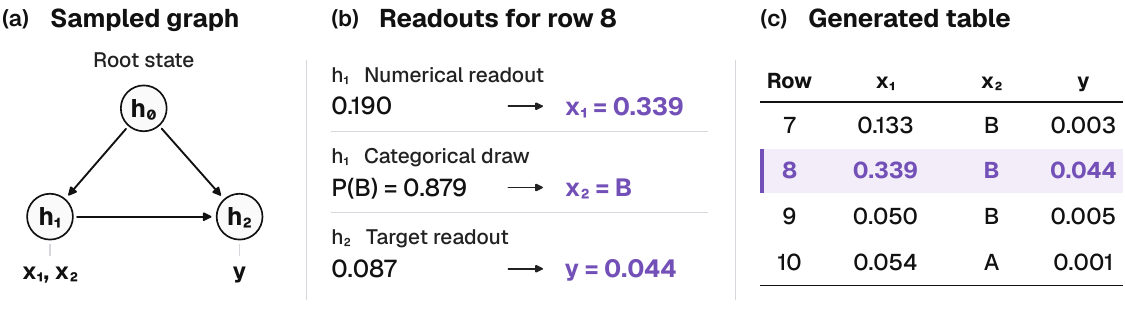}
  \caption{\textbf{From a structural causal model to a table.} The readouts for row~8 map node coordinates to numerical values and draw category B with probability 0.879. The highlighted cells show the resulting features and target alongside other rows from the same SCM.}
  \label{fig:pretraining-scm}
\end{figure}

\begin{figure}[t]
  \centering
  \includegraphics[width=\linewidth]{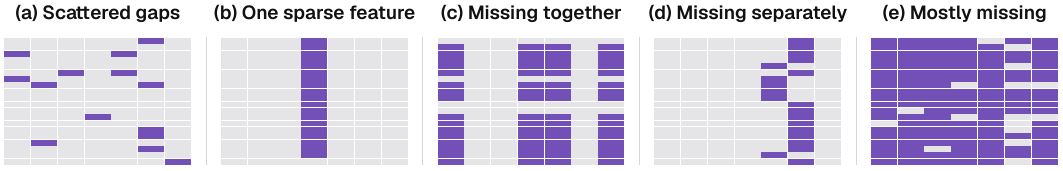}
  \caption{\textbf{Missing entries in generated tables.} Purple cells are missing and gray cells are observed. Each panel shows an excerpt from a different table in its original row and column order.}
  \label{fig:pretraining-overview}
\end{figure}

Causilo 1.5 is pretrained entirely on synthetic tables, with separate models for classification and regression. We begin with small tables to learn predictive relationships arising from diverse causal mechanisms. Subsequent training extends this learning to a broader range of table sizes to support size generalization. Each table supplies labeled context rows from which the model predicts the withheld targets of query rows. Over the full training process, the released classifier and regressor each see approximately 82 million synthetic tables. This is about 40\% fewer than the approximately 138 million tables per model implied by the full pretraining schedule reported for Kumo Tabular~\cite{qu2026kumotabular}.

\subsection{Synthetic Pretraining Data}
\label{sec:synthetic-data}

We generate synthetic pretraining tables from structural causal models (SCMs)~\cite{pearl2009causality}, as in TabPFN~\cite{hollmann2022tabpfn}.
For each table, we draw a directed acyclic graph of latent variables and a function for each non-root node.
Following TabICLv2~\cite{qu2026tabiclv2}, we assign each feature and the target to a node in the graph.
Some nodes supply several columns, while others remain unobserved. A feature and a target can therefore be statistically dependent when their nodes share a common ancestor.

To generate a row, we sample a vector at each root and evaluate the remaining nodes once their parents' vectors are available.
A node can transform the concatenated parent vectors or transform each parent separately and combine the results.
At a node assigned to a column, a readout maps part of the node's vector to a numerical value or a category.
In Figure~\ref{fig:pretraining-scm}, $h_1$ supplies features $x_1$ and $x_2$, and $h_2$ combines the states of $h_0$ and $h_1$ to produce the target $y$.
The same graph, functions, and readouts generate every context and query row of the table.

The resulting tables can have missing values in both numerical and categorical features (Figure~\ref{fig:pretraining-overview}). Some tables have occasional gaps across otherwise well-observed columns. In others, a feature has few recorded values even when neighboring columns are nearly complete. A query may therefore contain a feature for which the labeled context provides few examples of its relationship to the target.

\subsection{Prediction Tasks and Training Objectives}
\label{sec:training-objectives}

\begin{figure}[t]
  \centering
  \includegraphics[width=\linewidth]{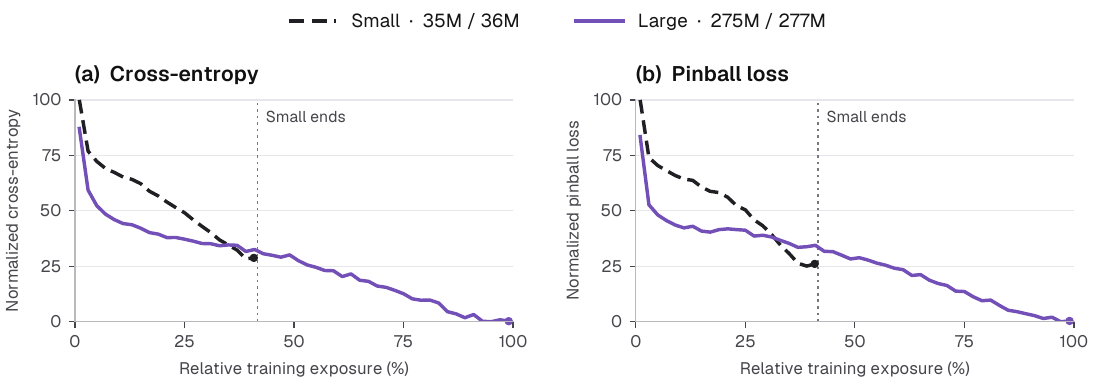}
  \caption{\textbf{Training loss by model size and exposure.} Points summarize the full logs by medians in non-overlapping 2\% exposure bins. Within each panel, both curves share a 0 to 100 min-max scale. Exposure is relative to Large's budget, and the dotted line marks the end of Small's training.}
  \label{fig:pretraining-loss}
\end{figure}

We train the classifier with cross-entropy loss.
For each query row $i$, this is the negative log probability assigned to its true class $y_i$, conditioned on its features $x_i$ and the labeled context $(X_{\mathcal C}, y_{\mathcal C})$.
The loss for a table is the mean cross-entropy over its query rows $\mathcal Q$,
\begin{equation}
\mathcal L_{\mathrm{cls}}
= -\frac{1}{|\mathcal Q|}\sum_{i\in\mathcal Q}
\log p_{\theta}(y_i\mid x_i,X_{\mathcal C},y_{\mathcal C}).
\label{eq:pretraining-cls}
\end{equation}

The regressor predicts 999 quantiles of the target distribution for each query row, conditioned on its features and the labeled context.
Let $\widehat q_{i,k}$ denote the predicted quantile for row $i$ at level $\tau_k=k/1000$, where $k=1,\ldots,999$.
We compute the pinball loss $\rho_{\tau_k}(u)$ using the residual $u=y_i-\widehat q_{i,k}$, where $y_i$ is the observed target.
We obtain the regression loss for a table by averaging the pinball loss over every query row in $\mathcal Q$ and all 999 quantile levels.
\begin{equation}
\begin{aligned}
\mathcal L_{\mathrm{reg}}
&=\frac{1}{999|\mathcal Q|}
\sum_{i\in\mathcal Q}\sum_{k=1}^{999}
\rho_{\tau_k}(y_i-\widehat q_{i,k}),\\
\rho_{\tau}(u)&=\max\{\tau u,(\tau-1)u\}.
\end{aligned}
\label{eq:pretraining-reg}
\end{equation}

\subsection{Optimization}
We optimize the matrix-valued weights in the attention and feed-forward layers with Muon~\cite{jordan2024muon}. Embeddings, normalization parameters, biases, and the remaining parameters use AdamW~\cite{loshchilov2019decoupled}. Muon orthogonalizes the updates to its parameter matrices, while AdamW adapts its updates using estimates of the first and second moments of the gradients. This division applies Muon to the large learned transformations and retains AdamW for the other parameters of the model.

\subsection{Scaling Model Capacity and Pretraining Data}
\label{sec:pretraining-scaling}

\begin{figure}[t]
  \centering
  \includegraphics[width=\linewidth]{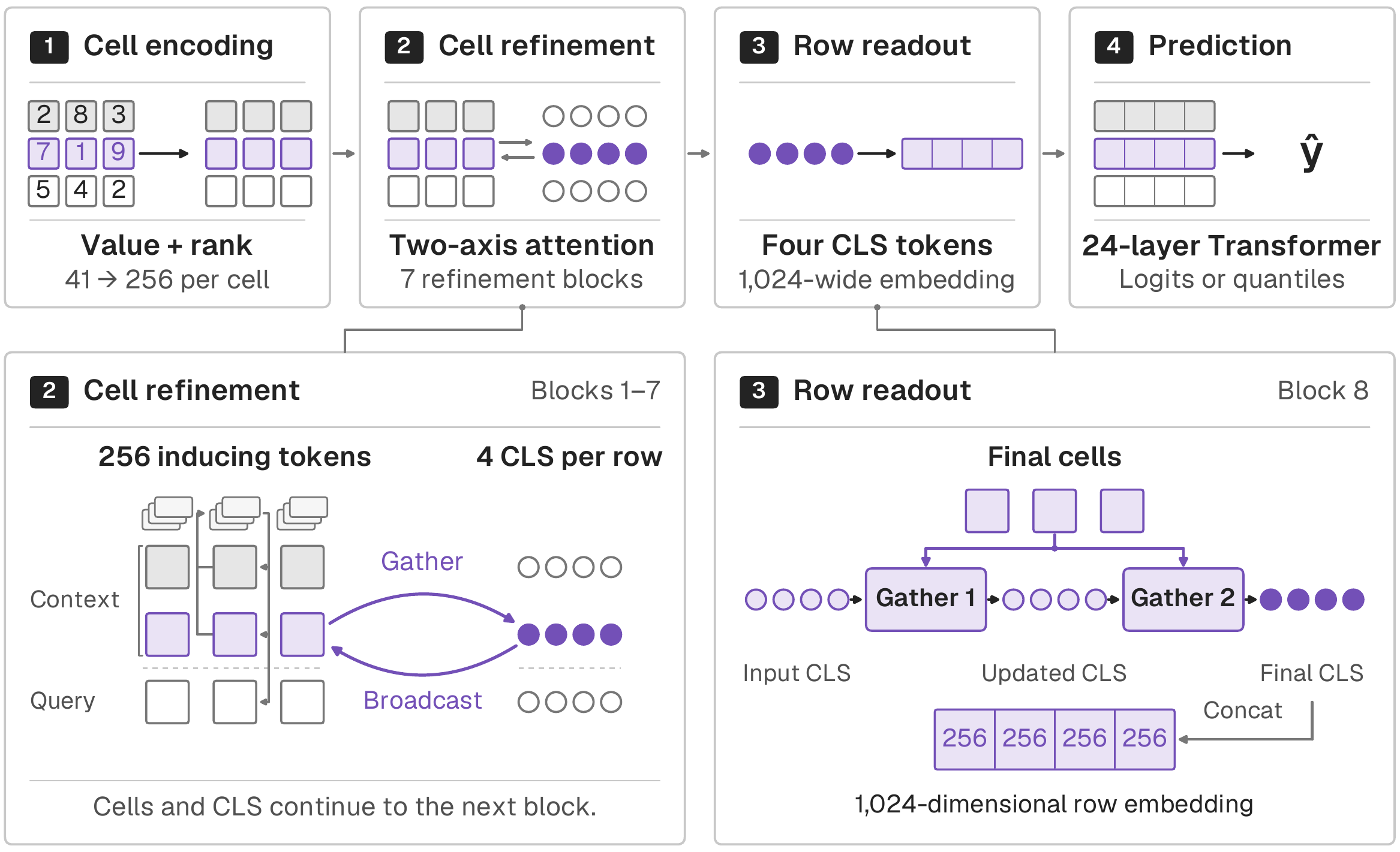}
  \caption{\textbf{Causilo 1.5 architecture.} The lower panels show cell refinement in the first seven blocks (left) and the final readout that combines four CLS tokens into a row embedding (right).}
  \label{fig:architecture}
\end{figure}

From Causilo 1.0 to 1.5, we doubled the cell width from 128 to 256 and the depth of the in-context Transformer from 12 to 24 layers. As a result, the classifier and regressor grew from roughly 36M parameters each to 275M and 277M, respectively. To match this added capacity, we also scaled up pretraining budget. During development, we also trained a 35M classifier and a 36M regressor, and refer to these smaller variants of Causilo 1.5 as Small and the released models as Large. Each Large model sees 2.4 times as many tables as its Small counterpart during initial pretraining on small tables, giving it more prediction tasks from which to learn.

We record all metrics on query rows of newly generated training tables before updating the model. Large reaches lower final training cross-entropy and pinball loss than Small (Figure~\ref{fig:pretraining-loss}). We compare Large at Small's allocated exposure and at the end of its own run. At each point, we average the logged metrics over the preceding 5\% of Large's allocated exposure. We compute relative reductions on the original loss scale. Between these two points, Large's training cross-entropy decreases by approximately 3.8\%, while its training pinball loss decreases by approximately 5.1\%.

The corresponding training prediction errors also decrease. Training classification error falls by 3.6\% over the same interval. Thus, the reduction in cross-entropy accompanies fewer incorrect class predictions on the training queries. For regression, the mean absolute error of the predicted median falls by 5.0\%, close to the 5.1\% reduction in pinball loss averaged over all 999 quantiles. The predicted median therefore improves alongside the loss averaged over all quantile levels. Across both tasks, additional pretraining improves probability or quantile predictions together with the class or median predictions made from each table's labeled context.

\section{Model Architecture}
\label{sec:model-architecture}

In this section, we describe the architecture of Causilo 1.5. Figure~\ref{fig:architecture} summarizes its main components, from the representation of individual cells to in-context prediction over rows.

\subsection{Cell Representations}

Given a table with labeled context rows and query rows whose targets are unknown, we first convert each preprocessed cell value into a token. Following the in-context empirical cumulative distribution function (ECDF) features of TabPFN-3.5~\cite{priorlabs2026tabpfn35}, we pair each value with its normalized midrank in its context column. This midrank is the fraction of finite context values below the cell value plus half the fraction equal to it. We encode the value with 16 learned frequencies and its midrank with four, using both sine and cosine at each frequency. The same linear projection maps every cell's value and 40 Fourier features to a 256-dimensional token without a column-position embedding.

For a missing value, the encoder zeros the scalar and its Fourier features and adds a learned missing-value vector after projection. It also zeros the rank features whenever the rank is unavailable. In a labeled context row, every cell receives an additional embedding of the row's target, obtained by projecting a one-hot class vector for classification or a scalar for regression.

\subsection{Alternating Column and Row Refinement}

Eight blocks then refine these tokens along the column and row axes (Figure~\ref{fig:architecture}, lower left). Within each column, 256 learned inducing tokens attend to the labeled context cells. All cells in the column, including those in query rows, then attend to the resulting summaries. Column attention uses four heads with shared weights across columns and separate inducing tokens in each block.

Each row exchanges information across features through four CLS tokens initialized from shared learned vectors. In the first seven blocks, these tokens use eight attention heads to attend to themselves and the cells in their row. The cells and CLS tokens then attend to these updated summaries, and a feed-forward layer updates the CLS tokens before the next block. The updated cells therefore return to column attention with information from other features in the same row.

The eighth block converts these refined cells into a single embedding per row. Its four CLS tokens read the final cells twice, with the second gather using the updated CLS tokens and the same cell representations. After a feed-forward update, we normalize the four tokens individually and concatenate them into a 1,024-dimensional row embedding.

Both the column and row blocks apply RMSNorm~\cite{zhang2019rmsnorm} before each residual update. Their feed-forward layers use SwiGLU~\cite{shazeer2020glu} with an expansion factor of two. Within each attention head, we normalize queries and keys by their root mean square~\cite{henry2020query}.

\subsection{In-Context Prediction}

To predict unknown targets, we pass the row embeddings to a 24-layer Transformer with eight heads. We add a separate target embedding to each context row. Each layer reads keys and values only from context rows, so each query prediction is independent of the other query rows. The final layer updates only query rows, which pass through RMS normalization, a 2,048-dimensional hidden layer with GELU~\cite{hendrycks2016gelu}, and a linear output projection. The classifier returns ten native class logits and the regressor returns 999 conditional quantiles at levels $k/1000$ for $k=1,\ldots,999$.

For $C$ context rows and $Q$ query rows, attention over these row embeddings costs $O(C^2+CQ)$, independently of the number of features $F$. The preceding cell refinement costs $O((C+Q)FM)$ within columns for $M=256$ inducing tokens and $O((C+Q)(FK+K^2))$ within rows for $K=4$ CLS tokens, making both operations linear in the number of features.

\begin{figure}[t]
  \centering
  \includegraphics[trim=30bp 9bp 12bp 181bp,clip,width=\linewidth]{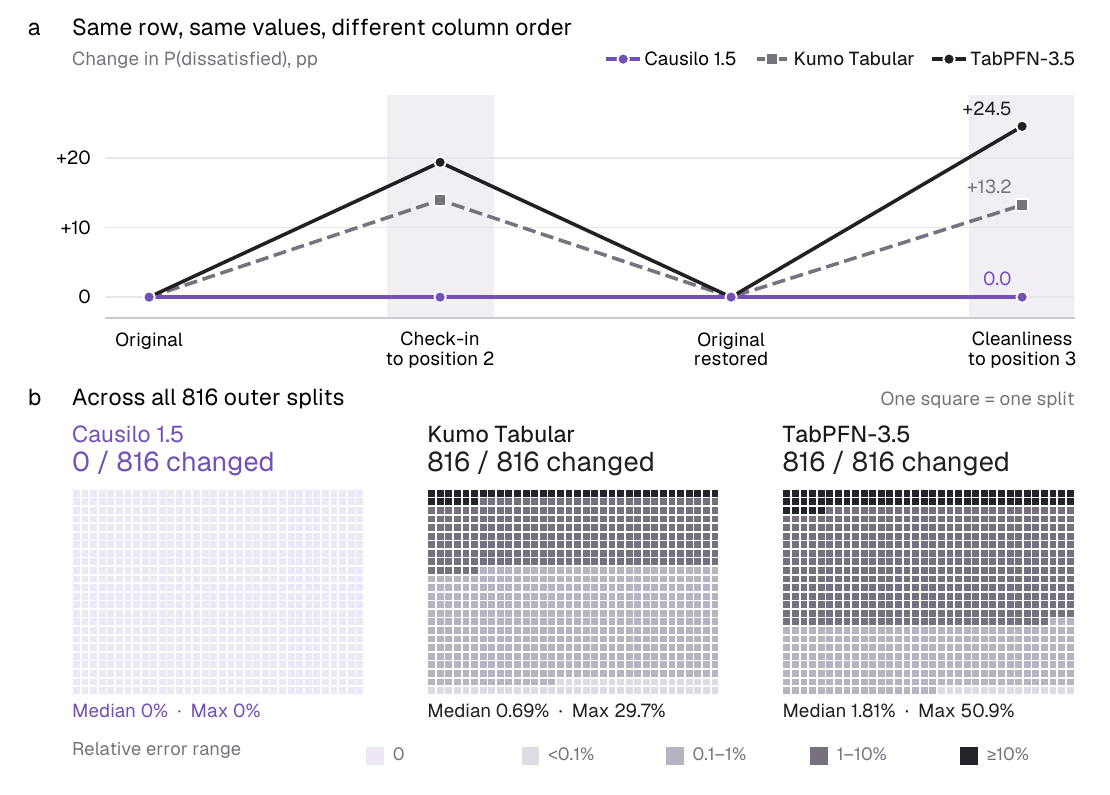}
  \caption{\textbf{Sensitivity to column order across 816 TabArena splits.} Each square represents one split. For each model, we sort splits by the difference between the highest and lowest errors across retained column orders, expressed as a percentage of the error in the original order.}
  \label{fig:column-order}
\end{figure}

\subsection{Bounded Query-Aware Softmax}
\label{sec:qass}

The attention operations above read different numbers of keys as the numbers of context rows and features vary. With ordinary softmax, attention can become more diffuse as more keys are introduced. Following QASSMax~\cite{qu2026tabiclv2}, we adapt each normalized query to both its content and the number of keys. As in Causilo 1.0, we bound this scaling to keep it positive and limit the resulting attention logits.

For a normalized attention query $q_h$ in head $h$ and $n$ keys, we rescale each coordinate as
\begin{equation}
\widetilde q_{h,i}
=
q_{h,i}
B_8\!\left(f_{h,i}(\log n)\right)
B_2\!\left(g_i(q_h)\right),
\qquad
B_L(z)
=
\exp\!\left[
(\log L)\tanh\!\left(\frac{z}{\log L}\right)
\right].
\label{eq:bounded-qass}
\end{equation}
Here, $f$ learns a scale for every head coordinate from the key count, while $g$ learns a scale from the query vector. The function $B_L$ maps an unconstrained value to a positive multiplier between $1/L$ and $L$. The combined multiplier lies between $1/16$ and $16$, preserving the sign of each query coordinate while adapting attention to the key count and query content.

\subsection{Column-Order Invariance}
\label{sec:column-invariance}

One important property of the Causilo 1.5 architecture is column-order invariance. Applying the same column permutation to context and query rows leaves its predictions unchanged. The shared cell encoder and column attention follow each feature to its new position. In a row gather, reordering keys and values together leaves each CLS token's attention-weighted sum unchanged. Broadcasting these summaries preserves the cell permutation across all eight blocks. The final CLS tokens therefore give the same row embedding in their fixed slot order. For any feature permutation $P$ that carries fitted transformations with their features, the predictor satisfies in exact arithmetic
\begin{equation}
  f_\theta(X_{\mathcal C}P,y_{\mathcal C},X_{\mathcal Q}P)
  = f_\theta(X_{\mathcal C},y_{\mathcal C},X_{\mathcal Q}).
  \label{eq:column-invariance}
\end{equation}

We tested this invariance on all 816 outer splits across 51 TabArena datasets. On each split, all models saw the same eight random permutations and up to four single-column moves. We fitted each model on the full training partition in each order, including the original order and a repeat to measure run-to-run variation. The comparison used eight estimators for Causilo 1.5, 16 for Kumo Tabular, and the default configuration for TabPFN-3.5. We measured $1-\mathrm{AUC}$ on the 30 binary tasks, log loss on the eight multiclass tasks, and RMSE on the 13 regression tasks.

Causilo 1.5 returned identical predictions and errors in every retained comparison. Both baselines showed a change in error on all 816 splits (Figure~\ref{fig:column-order}). The median relative error range was 0.69\% for Kumo Tabular and 1.81\% for TabPFN-3.5. We also counted changes to the predicted class for each of the 2,572,316 classification test predictions. At least one reordering flipped the class for 7,675 predictions (0.30\%) with Kumo Tabular and 16,217 predictions (0.63\%) with TabPFN-3.5.
\section{Inference}
\label{sec:inference}

\begin{table}[t]
  \caption{\textbf{Feature views by inference configuration.} Entries count estimators assigned to each view. The eight-estimator mixture is shared by classification and regression.}
  \label{tab:inference-views}
  \centering
  \small
  \setlength{\tabcolsep}{10pt}
  \begin{tabular}{lrrrr}
    \toprule
    \textbf{Configuration} & \textbf{Estimators} & \textbf{\textcolor{black}{Base}} & \textbf{\textcolor{black}{Robust}} & \textbf{\textcolor{black}{Rank-Gaussian}} \\
    \midrule
    Causilo 1.5 Light & 1 & 1 & 0 & 0 \\
    Classification & 4 & 2 & 2 & 0 \\
    Regression & 8 & 4 & 2 & 2 \\
    Classification, explicit eight estimators & 8 & 4 & 2 & 2 \\
    \bottomrule
  \end{tabular}
\end{table}

Causilo 1.5 predicts query targets from a labeled context without updating its pretrained weights. In this section, we describe how we encode the input table, construct inference configurations, and combine their predictions for classification and regression.

\subsection{Context-Fitted Encoding}

All encoding mappings are fitted on the labeled context and reused for query rows. We encode categorical features with ordinal codes. For columns with more than 50 observed levels, we add $\log(1+n_c)$, where $n_c$ is the context count of category $c$, as in Kumo Tabular~\cite{qu2026kumotabular}. This represents each column numerically while preserving missing context and query entries for the cell encoder.

Missing cells remain missing for the encoder. Unseen text categories receive a missing ordinal code and zero frequency when a count feature is present. Unseen numeric categories between observed levels receive interpolated codes and frequencies to preserve their relative positions. With multiple context observations, we remove constant and entirely missing columns while retaining features with constant observed values and varying missingness.

\subsection{Inference-Time Ensembling}

A TFM can produce different predictions from different representations of the same table. Inference-time ensembling combines these predictions to reduce dependence on any one representation, as in Causilo 1.0, Kumo Tabular, and TabPFN-3.5. Each ensemble member, or estimator, applies the same pretrained model to a transformed representation of the table. Causilo 1.5 varies numerical scaling, feature signs, and target encodings to construct these representations, then combines their predictions after undoing the target transformations.

Causilo 1.5 uses four estimators for classification and eight for regression by default. Users can also request eight classification estimators or select \textbf{Causilo 1.5 Light}, which uses a single estimator. These configurations allocate different amounts of inference computation to the same pretrained model without requiring separately trained weights for each estimator.

\subsection{Estimator Preprocessing}

Rescaling changes a feature's Fourier encoding even when its context ranks remain unchanged (Section~\ref{sec:model-architecture}). We therefore construct three feature views, each a different normalization of the encoded columns. Each transformation is fitted on context values and reused for queries. Table~\ref{tab:inference-views} gives the allocation of estimators to these views for each configuration.

\paragraph{Base.}
The Base view standardizes each feature using the mean and population standard deviation of observed context values, adding $10^{-6}$ to the denominator. This removes differences in units while preserving relative distances before any further transformation of the feature values.

\paragraph{Robust.}
For standardized values $z$, we subtract the context median $m$ and divide by the interquartile range $q$, replacing a zero range with one. Following Kumo Tabular, we apply
\begin{equation}
  r=\frac{z-m}{q},\qquad
  s(r)=\frac{r}{\sqrt{1+(r/3)^2}}.
  \label{eq:robust-view}
\end{equation}
Median and interquartile scaling reduce sensitivity to extreme observations. The soft limit is approximately linear near zero and approaches $\pm3$ in the tails while preserving numerical order.

\paragraph{Rank-Gaussian.}
As in Kumo Tabular, we include a rank-Gaussian view. We map context midranks through the inverse standard normal cumulative distribution function and standardize the scores. Query probabilities are interpolated between context values and held at endpoint probabilities outside their range. As in Causilo 1.0, missing context cells are temporarily mean-filled to fit the transform and restored before evaluation. This complements Base with rank-based spacing while discarding distinctions among query values outside the observed context range.

\paragraph{Shared tail compression.}
For each view, we estimate four-standard-deviation bounds, exclude values outside them, and recompute the bounds from the remaining context values. For the resulting interval $[a,b]$, we apply
\begin{equation}
  T(u)=c+\operatorname{arsinh}(u-c),\qquad
  c=\operatorname{clip}(u,a,b).
  \label{eq:inference-tail}
\end{equation}
This leaves the central interval unchanged and compresses deviations logarithmically, preserving distinct tail values instead of clipping them to a shared boundary.

\paragraph{Feature and target transformations.}
The first estimator preserves feature and target orientations. Subsequent estimators use seeded transformations to vary the representation of the table.

After normalization, each member multiplies every encoded feature by $+1$ or $-1$, with $\lfloor E/2\rfloor$ negative signs per feature across $E$ estimators. Reflection preserves pairwise distances while changing Fourier and rank representations. Even-sized ensembles balance the two orientations of each feature.

To preserve column-order symmetry (Section~\ref{sec:column-invariance}), we assign signs after ordering encoded columns by context contents. Identical context columns share sign patterns, and their query values are sorted within each row. These rules keep each feature associated with the same transformation when columns are reordered, including columns with identical context contents.

For classification with $K$ classes, members cyclically shift class indices, starting at zero and visiting the remaining shifts in seeded random order before repeating. Each class occupies every output index over a complete cycle. Regression alternates the standardized target's sign across members.

\subsection{Prediction Aggregation}

\paragraph{Classification.}
We average class-aligned logits $\widetilde\ell_e(x)$ and apply softmax with temperature one,
\begin{equation}
  p(y=k\mid x)
  =\operatorname{softmax}_k\!\left(
    \frac{1}{E}\sum_{e=1}^{E}\widetilde\ell_e(x)
  \right).
  \label{eq:inference-classification}
\end{equation}
This gives the normalized geometric mean of the aligned class probabilities across estimators.

Above ten classes, error-correcting output codes use one estimator per code row, overriding $E$. We average log probabilities over rows representing each class and normalize across classes.

\paragraph{Regression.}
We sort each member's quantiles and undo target negation with $\widetilde Q_e(\tau)=-Q_e(1-\tau)$. At each quantile level, we average the restored predictions after trimming $t=\lfloor E/4\rfloor$ from each end,
\begin{equation}
  \overline Q(\tau)
  =\frac{1}{E-2t}\sum_{e=t+1}^{E-t}\widetilde Q_{(e)}(\tau),
  \label{eq:inference-regression}
\end{equation}
where $\widetilde Q_{(e)}$ denotes the $e$th smallest prediction. Eight estimators contribute their middle four predictions. We standardize and restore targets in float64 to retain precision around large means.

Requested quantiles use linear interpolation within the native grid and log-probability extrapolation beyond it. The mean integrates the trimmed curve with endpoints extended to the observed target range. Below four estimators, we average native quantiles within and across members.

\subsection{Causilo 1.5 Light}

Causilo 1.5 Light uses a single Base estimator with the original feature and target orientations. It retains the common encoding, standardization, and tail compression, but adds no alternative feature views or ensemble transformations. We regard strong prediction from this minimal configuration as a desirable direction for tabular foundation models. Adaptation to a new table should come primarily from the pretrained model and the information supplied by its labeled context, with additional inference computation providing an optional means of improving predictions.
\section{Evaluation}
\label{sec:evaluation}

We evaluate the same pretrained classifier and regressor across ten benchmarks. We begin with general tabular prediction, then hold text and image encoders fixed to measure how much the choice of tabular predictor matters. Finally, we evaluate both models on spectroscopy and biomedical data, where measurements can greatly outnumber labeled examples. Bold numerical entries identify the best predictive score within each comparison, determined before rounding.

\begingroup
\setcounter{topnumber}{1}
\setcounter{bottomnumber}{1}
\renewcommand{\topfraction}{.82}
\renewcommand{\textfraction}{.12}

\subsection{General Tabular Prediction}

We use TabArena~\cite{erickson2026tabarena}, BeyondArena~\cite{purucker2026beyond}, and TALENT~\cite{liu2025talent} to evaluate classification and point regression. ScoringBench~\cite{landsgesell2026scoringbench} extends the comparison to probabilistic regression by evaluating both point predictions and predictive distributions.

\begin{figure}[!t]
\centering
\input{figures/tabarena-elo}

\input{figures/tabarena-pareto}
\end{figure}

\subsubsection{TabArena}

TabArena evaluates classification and regression on 51 datasets across 816 splits. Its shared evaluation framework compares pretrained models with conventional tabular learners, measuring predictive performance alongside the time required to fit and predict on each dataset.

\paragraph*{Combined Elo.}

Causilo 1.5 leads the combined comparison at 2,037 Elo, compared with 2,002 for LimiX-2, while Light ranks third at 1,977 Elo. On classification, Causilo 1.5 scores 1,985 Elo, compared with 1,963 for LimiX-2. The lead widens on regression, where Causilo reaches 2,557 Elo. Light also surpasses Kumo Tabular and TabPFN-3.5 in combined Elo using a single estimator.

\begin{figure}[!t]
\centering
\includegraphics[width=\linewidth]{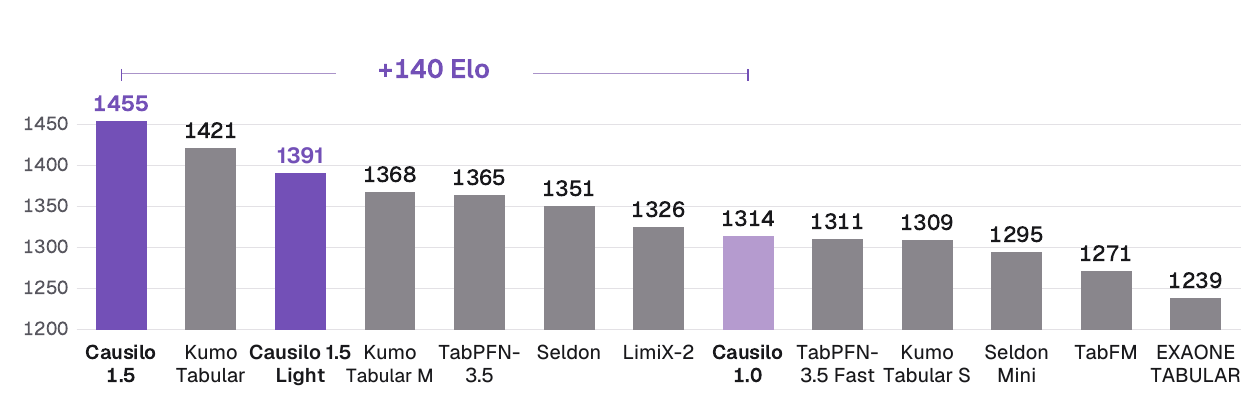}
\caption{\textbf{BeyondArena combined Elo.} The thirteen highest-rated configurations. Causilo 1.5 ranks first at 1,455 Elo, followed by Kumo Tabular at 1,421. The single-estimator Light configuration ranks third at 1,391 Elo, ahead of TabPFN-3.5 at 1,365. Purple bars identify Causilo 1.5 configurations, and the bracket marks the 140-point gain over Causilo 1.0.}
\label{fig:ba-all}

\end{figure}

\paragraph*{Fit and prediction time.}

The estimator count provides a direct accuracy--runtime tradeoff without changing either checkpoint. Figure~\ref{fig:ta-pareto} places four configurations in one joint Elo pool. A single estimator reaches 1,967 Elo in 0.56 seconds per 1,000 rows, already exceeding Kumo Tabular at 1,962 Elo and 2.63 seconds. Two estimators raise the score to 2,002 Elo in 0.86 seconds, exceeding LimiX-2 at 1,999 Elo. Four estimators reach 2,029 Elo in 1.12 seconds, and eight reach 2,041 in 1.76 seconds. Each configuration therefore offers higher accuracy than the external frontier at its time budget, from a single prediction pass to the full eight-member ensemble. 

\subsubsection{BeyondArena}

\begin{wrapfigure}{r}{0.52\textwidth}
\vspace{-0.5\baselineskip}
\centering
\includegraphics[width=\linewidth,trim=0 0 0 14,clip]{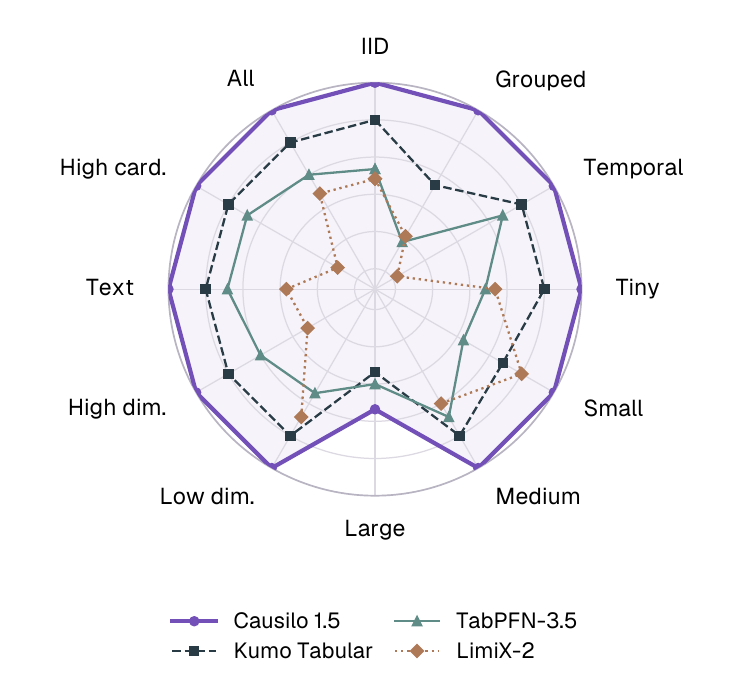}
\caption{\textbf{BeyondArena Core2K ranks by data regime.} The outer ring marks first place and each inward ring doubles in rank.}
\label{fig:ba-subgroup-elo}
\end{wrapfigure}

BeyondArena extends evaluation to 142 datasets with different sample sizes, feature counts, and split structures. The Core2K comparison covers 2,000 splits, including held-out groups and temporal splits that test prediction beyond random splits.

\paragraph*{Combined Elo.}

Causilo 1.5 scores 1,455 Elo, compared with 1,421 for Kumo Tabular, and Light ranks third at 1,391 Elo. Causilo leads the classification comparison by 40 Elo and the regression comparison by 15 Elo, with Kumo Tabular second in both pools (Figure~\ref{fig:ba-all}).

\paragraph*{Performance across data regimes.}

The rankings for the timed submission show where the accuracy advantage holds (Figure~\ref{fig:ba-subgroup-elo}). Causilo 1.5 leads ten of eleven subsets, including grouped and temporal splits. On the largest tables, with more than 100,000 training rows, it ranks fifth overall and first among the tabular foundation models on that subset.

\begin{table}[!t]
\caption{\textbf{TALENT Elo by task type.} The ten leading configurations are ordered by overall Elo. Binary, multiclass, and regression ratings are computed in separate pools for their corresponding task types.}
\label{tab:talent-types}
\centering\small\renewcommand{\arraystretch}{1.09}
\begin{tabular*}{\linewidth}{@{\extracolsep{\fill}}lrrrr@{}}
\toprule
\textbf{Model} & \textbf{Overall} & \textbf{Binary} & \textbf{Multiclass} & \textbf{Regression} \\
\midrule
\noalign{\begingroup\color{ReportAccent!8}\hrule width\linewidth height\dimexpr\ht\csname @arstrutbox\endcsname+\dp\csname @arstrutbox\endcsname\relax\vskip-\dimexpr\ht\csname @arstrutbox\endcsname+\dp\csname @arstrutbox\endcsname\relax\endgroup}
\textbf{Causilo 1.5} & \textbf{1,979} & 1,906 & \textbf{1,983} & \textbf{2,121} \\
Kumo Tabular & 1,964 & \textbf{1,910} & 1,982 & 2,057 \\
\noalign{\begingroup\color{ReportAccent!8}\hrule width\linewidth height\dimexpr\ht\csname @arstrutbox\endcsname+\dp\csname @arstrutbox\endcsname\relax\vskip-\dimexpr\ht\csname @arstrutbox\endcsname+\dp\csname @arstrutbox\endcsname\relax\endgroup}
\textbf{Causilo 1.5 Light} & 1,931 & 1,863 & 1,954 & 2,049 \\
Kumo Tabular M & 1,913 & 1,883 & 1,911 & 2,000 \\
LimiX-2 & 1,912 & 1,891 & 1,967 & 1,932 \\
TabPFN-3.5 & 1,882 & 1,863 & 1,893 & 1,938 \\
LATTICE Small & 1,852 & 1,829 & 1,862 & 1,929 \\
TabFM & 1,851 & 1,850 & 1,949 & 1,814 \\
Causilo 1.0 & 1,806 & 1,802 & 1,826 & 1,844 \\
LATTICE Tiny & 1,786 & 1,778 & 1,815 & 1,828 \\
\bottomrule
\end{tabular*}

\par\vspace{16pt}
\caption{\textbf{Normalized ScoringBench scores.} The ten leading configurations by normalized CRPS over 98 datasets and 480 folds. Higher is better in all four columns.}
\label{tab:scoring-metrics}
\centering\small\renewcommand{\arraystretch}{1.09}
\begin{tabular*}{\linewidth}{@{\extracolsep{\fill}}lrrrr@{}}
\toprule
\textbf{Model} & \textbf{CRPS} & \textbf{RMSE} & \textbf{MAE} & \textbf{$R^2$} \\
\midrule
\noalign{\begingroup\color{ReportAccent!8}\hrule width\linewidth height\dimexpr\ht\csname @arstrutbox\endcsname+\dp\csname @arstrutbox\endcsname\relax\vskip-\dimexpr\ht\csname @arstrutbox\endcsname+\dp\csname @arstrutbox\endcsname\relax\endgroup}
\textbf{Causilo 1.5} & \textbf{0.7771} & \textbf{0.7775} & 0.8325 & \textbf{0.6738} \\
LimiX-2 & 0.7743 & 0.7196 & \textbf{0.8333} & 0.6131 \\
\noalign{\begingroup\color{ReportAccent!8}\hrule width\linewidth height\dimexpr\ht\csname @arstrutbox\endcsname+\dp\csname @arstrutbox\endcsname\relax\vskip-\dimexpr\ht\csname @arstrutbox\endcsname+\dp\csname @arstrutbox\endcsname\relax\endgroup}
\textbf{Causilo 1.5 Light} & 0.7528 & 0.7355 & 0.8016 & 0.6370 \\
Kumo Tabular & 0.7464 & 0.7343 & 0.8015 & 0.6305 \\
Kumo Tabular M & 0.7120 & 0.6945 & 0.7612 & 0.6026 \\
TabPFN-3.5 & 0.6917 & 0.6519 & 0.7078 & 0.5769 \\
Mitra-2 (50 steps) & 0.6735 & 0.6516 & 0.6862 & 0.5805 \\
Kumo Tabular S & 0.6424 & 0.6101 & 0.6610 & 0.5451 \\
TabPFN-3.5 Fast & 0.6321 & 0.5780 & 0.6445 & 0.5193 \\
Causilo 1.0 & 0.6144 & 0.6063 & 0.6152 & 0.5479 \\
\bottomrule
\end{tabular*}

\end{table}

\subsubsection{TALENT}

TALENT tests whether the advantage persists over a broader collection of 300 datasets, with 120 binary, 80 multiclass, and 100 regression tasks. Causilo 1.5 leads the 50-entry combined comparison at 1,979 Elo, fifteen points ahead of Kumo Tabular. The difference is concentrated in regression, where it reaches 2,121 Elo against 2,057 for Kumo (Table~\ref{tab:talent-types}). Classification remains competitive, with a four-point deficit on binary tasks and a lead of less than one Elo on multiclass tasks.

\subsubsection{ScoringBench}

ScoringBench asks whether accurate point predictions are accompanied by accurate predictive distributions. Causilo 1.5 reaches 2,284 CRPS Elo against 2,260 for Kumo Tabular. Under the benchmark's normalized aggregation, it leads on CRPS, RMSE, and $R^2$, while LimiX-2 narrowly leads on MAE (Table~\ref{tab:scoring-metrics}). The gain therefore covers both distributions and point predictions.

\subsection{Multimodal Prediction}

Tables can contain text or images alongside numerical and categorical features. We encode these columns into numerical features and evaluate the same pretrained Causilo 1.5 models on STRABLE~\cite{blayer2026strablebenchmarkingtabularmachine} and MulTaBench~\cite{arazi2026multabench}. Every comparison holds the encoder fixed, so a gain reflects how effectively the tabular predictor uses the available representation. Causilo 1.5 leads in 18 of the 21 encoder settings in Table~\ref{tab:matched-encoders}, covering sparse string features, semantic embeddings, and label-adapted representations across tables with text or image columns.

\begin{table}[tb]
\caption{\textbf{Elo under matched encoders.} Each margin compares Causilo 1.5 with the highest-rated external predictor using the same encoder and is calculated before rounding the ratings.}
\label{tab:matched-encoders}
\centering
\small
\renewcommand{\arraystretch}{1.09}
\setlength{\tabcolsep}{3pt}
\begin{tabular*}{\linewidth}{@{\extracolsep{\fill}}l r l r r@{}}
\toprule
\textbf{Encoder} & \textbf{\textcolor{black}{Causilo 1.5}} & \textbf{Closest competitor} & \textbf{Elo} & \textbf{Margin} \\
\midrule
\noalign{\begingroup\color{ReportAccent!8}\hrule width\linewidth height\dimexpr\ht\csname @arstrutbox\endcsname+\dp\csname @arstrutbox\endcsname\relax\vskip-\dimexpr\ht\csname @arstrutbox\endcsname+\dp\csname @arstrutbox\endcsname\relax\endgroup}
\multicolumn{4}{l}{\textbf{STRABLE}} & \textcolor{black}{\textbf{5 / 6 first}} \\
TF-IDF & \textcolor{black}{\textbf{1,876}} & Kumo Tabular & 1,821 & \textcolor{black}{+55} \\
MiniLM & \textcolor{black}{1,737} & Kumo Tabular & \textbf{1,765} & $-27$ \\
Llama 3.1 & \textcolor{black}{\textbf{1,888}} & Kumo Tabular & 1,803 & \textcolor{black}{+85} \\
Qwen3 & \textcolor{black}{\textbf{1,941}} & Kumo Tabular & 1,831 & \textcolor{black}{+111} \\
TILE-8B & \textcolor{black}{\textbf{1,917}} & Kumo Tabular & 1,895 & \textcolor{black}{+22} \\
LightTAR & \textcolor{black}{\textbf{1,820}} & Kumo Tabular & 1,786 & \textcolor{black}{+34} \\
\noalign{\begingroup\color{ReportAccent!8}\hrule width\linewidth height\dimexpr\ht\csname @arstrutbox\endcsname+\dp\csname @arstrutbox\endcsname\relax\vskip-\dimexpr\ht\csname @arstrutbox\endcsname+\dp\csname @arstrutbox\endcsname\relax\endgroup}
\multicolumn{4}{l}{\textbf{MulTaBench Text}} & \textcolor{black}{\textbf{7 / 9 first}} \\
Frozen-S & \textcolor{black}{\textbf{1,819}} & Kumo Tabular & 1,802 & \textcolor{black}{+17} \\
Frozen-L & \textcolor{black}{\textbf{1,889}} & Kumo Tabular & 1,868 & \textcolor{black}{+21} \\
TAR-S & \textcolor{black}{\textbf{1,807}} & Kumo Tabular & 1,789 & \textcolor{black}{+18} \\
TAR-L & \textcolor{black}{\textbf{1,921}} & Kumo Tabular & 1,906 & \textcolor{black}{+15} \\
LightTAR-S & \textcolor{black}{\textbf{1,805}} & Kumo Tabular & 1,793 & \textcolor{black}{+12} \\
LightTAR-L & \textcolor{black}{1,808} & LimiX-2 & \textbf{1,813} & $-6$ \\
TF-IDF & \textcolor{black}{\textbf{1,684}} & LimiX-2 & 1,663 & \textcolor{black}{+22} \\
TILE & \textcolor{black}{1,816} & Kumo Tabular & \textbf{1,829} & $-12$ \\
CASE & \textcolor{black}{\textbf{2,041}} & Kumo Tabular & 2,015 & \textcolor{black}{+26} \\
\noalign{\begingroup\color{ReportAccent!8}\hrule width\linewidth height\dimexpr\ht\csname @arstrutbox\endcsname+\dp\csname @arstrutbox\endcsname\relax\vskip-\dimexpr\ht\csname @arstrutbox\endcsname+\dp\csname @arstrutbox\endcsname\relax\endgroup}
\multicolumn{4}{l}{\textbf{MulTaBench Image}} & \textcolor{black}{\textbf{6 / 6 first}} \\
Frozen-S & \textcolor{black}{\textbf{1,881}} & Kumo Tabular & 1,837 & \textcolor{black}{+44} \\
Frozen-L & \textcolor{black}{\textbf{1,992}} & Kumo Tabular & 1,950 & \textcolor{black}{+41} \\
TAR-S & \textcolor{black}{\textbf{1,777}} & Kumo Tabular & 1,754 & \textcolor{black}{+23} \\
TAR-L & \textcolor{black}{\textbf{1,909}} & Kumo Tabular & 1,887 & \textcolor{black}{+22} \\
LightTAR-S & \textcolor{black}{\textbf{1,944}} & Kumo Tabular & 1,902 & \textcolor{black}{+42} \\
LightTAR-L & \textcolor{black}{\textbf{2,014}} & LimiX-2 & 1,980 & \textcolor{black}{+34} \\
\bottomrule
\end{tabular*}
\end{table}

\subsubsection{STRABLE}

STRABLE retains the string-valued columns of 108 real-world tables, including names, codes, categories, and free text. Its six encoder settings expose different aspects of this information. TF-IDF represents character patterns, while MiniLM~\cite{wang2020minilm} produces compact semantic embeddings that are reduced to 30 principal components. Llama 3.1~\cite{grattafiori2024llama3} and Qwen3-Embedding~\cite{zhang2025qwen3embedding} encode individual cells with larger language models, retaining the first 30 embedding coordinates in the settings evaluated here. These representations are concatenated with the other features, allowing prediction to combine encoded strings with the structured measurements in each table.

TILE-8B~\cite{lefebvre2026tile} instead embeds each string in the context of its row. It extracts intermediate Llama 3.1 representations, pools them by column, and retains numerical and categorical features through separate paths. LightTAR~\cite{shapira2026lighttar} keeps its encoder frozen but augments PCA features with supervised directions extracted from the final and intermediate layers. Together, these settings test representations that differ in lexical detail, row context, and access to the training labels.

With TF-IDF, Causilo 1.5 reaches 1,876 Elo and Light reaches 1,826, both ahead of Kumo Tabular at 1,821. Causilo also leads with Llama 3.1, Qwen3, TILE-8B, and LightTAR, with its largest margin of 111 Elo under Qwen3. MiniLM is the sole exception, where Kumo leads by 27 Elo. The five first-place results show that Causilo's advantage extends from character-based representations to language-model features, without requiring a particular string encoder to be effective.

\subsubsection{MulTaBench Text}

MulTaBench evaluates prediction on tables that combine structured features with text or images. It comprises separate text and image tracks, each covering 40 datasets and six folds. Both tracks compare frozen and task-adapted representations, allowing us to examine how the choice of encoder affects the relative performance of tabular predictors.

The text track compares nine representations. Frozen-S and Frozen-L extract features from the small and large E5 encoders~\cite{wang2024e5}, respectively, and reduce each text column to 30 principal components. TAR-S and TAR-L first adapt the corresponding encoder to the training labels, while LightTAR-S and LightTAR-L add supervised projection directions without updating encoder weights. The comparison also includes TF-IDF, TILE, and CASE~\cite{schindler2026case}, which augments the table with row embeddings conditioned on labeled training examples. This tests both general-purpose features and representations aligned with the training labels under the same comparison protocol.

\begin{table}[!t]
\caption{\textbf{RamanBench Elo.} The ten configurations are ordered by combined Elo over 135 tasks. Classification and regression ratings use their respective official comparison pools.}
\label{tab:raman-results}
\centering\small\renewcommand{\arraystretch}{1.10}
\begin{tabular*}{\linewidth}{@{\extracolsep{\fill}}lrrr@{}}
\toprule
\textbf{Model} & \textbf{Overall} & \textbf{Classification} & \textbf{Regression} \\
\midrule
\noalign{\begingroup\color{ReportAccent!8}\hrule width\linewidth height\dimexpr\ht\csname @arstrutbox\endcsname+\dp\csname @arstrutbox\endcsname\relax\vskip-\dimexpr\ht\csname @arstrutbox\endcsname+\dp\csname @arstrutbox\endcsname\relax\endgroup}
\textbf{Causilo 1.5} & \textbf{1,526} & 1,506 & 1,538 \\
Kumo Tabular & 1,525 & 1,469 & \textbf{1,545} \\
\noalign{\begingroup\color{ReportAccent!8}\hrule width\linewidth height\dimexpr\ht\csname @arstrutbox\endcsname+\dp\csname @arstrutbox\endcsname\relax\vskip-\dimexpr\ht\csname @arstrutbox\endcsname+\dp\csname @arstrutbox\endcsname\relax\endgroup}
\textbf{Causilo 1.5 Light} & 1,523 & \textbf{1,512} & 1,534 \\
Kumo Tabular M & 1,492 & 1,415 & 1,516 \\
Chakra-Tab Full & 1,477 & 1,455 & 1,488 \\
Chakra-Tab & 1,472 & 1,451 & 1,483 \\
Kumo Tabular S & 1,467 & 1,399 & 1,489 \\
RamanPFN & 1,463 & 1,422 & 1,479 \\
TabFM & 1,450 & 1,459 & 1,456 \\
TabFM-Plus & 1,449 & 1,434 & 1,459 \\
\bottomrule
\end{tabular*}

\end{table}

Causilo 1.5 leads in seven of the nine settings. It reaches 1,819 Elo with Frozen-S against 1,802 for Kumo Tabular, and 2,041 with CASE against 2,015 for Kumo. The remaining settings place Causilo second, twelve Elo behind Kumo with TILE and six behind LimiX-2 with LightTAR-L. Its lead with both frozen and target-aware features shows that a strong tabular predictor remains valuable after the upstream representation has already been adapted to the task.

\subsubsection{MulTaBench Image}

The image track uses small and large DINOv3 encoders~\cite{simeoni2025dinov3} under the same Frozen, TAR, and LightTAR alternatives. Frozen features provide general-purpose visual representations, TAR adapts the visual encoder to the labels, and LightTAR extracts additional predictive directions from its frozen layers. The feature matrix combines visual representations with numerical and categorical measurements, so the predictor can use both sources of information.

Causilo 1.5 ranks first in all six image settings, with margins of 22 to 44 Elo over the strongest external predictor using the same features. With Frozen-S, it reaches 1,881 Elo and Light reaches 1,841, both ahead of the strongest external score of 1,837. The lead also holds for both encoder sizes after TAR or LightTAR adaptation. The same pretrained models therefore retain their lead across both encoder sizes and all three ways of adapting the visual features.

\subsection{Scientific Prediction}

Scientific tables often contain many correlated measurements but relatively few labeled examples. We evaluate Causilo 1.5 on spectral intensities, molecular profiles, and broader biomedical prediction tasks. These benchmarks test whether the same pretrained classifier and regressor can use measurements from different scientific domains without adapting their weights to each dataset.

\begin{table}[!t]
\caption{\textbf{TabBench-Bio Strict Elo.} All configurations use 100 training rows and at most 10,000 features. Separate task pools cover 32 classification and twelve regression targets.}
\label{tab:strict-bio}
\centering\small\renewcommand{\arraystretch}{1.09}
\begin{tabular*}{\linewidth}{@{\extracolsep{\fill}}lrrrr@{}}
\toprule
\textbf{Model} & \textbf{Overall} & \textbf{Classification} & \textbf{Regression} & \textbf{Targets} \\
\midrule
\noalign{\begingroup\color{ReportAccent!8}\hrule width\linewidth height\dimexpr\ht\csname @arstrutbox\endcsname+\dp\csname @arstrutbox\endcsname\relax\vskip-\dimexpr\ht\csname @arstrutbox\endcsname+\dp\csname @arstrutbox\endcsname\relax\endgroup}
\textbf{Causilo 1.5} & \textbf{1,251} & 1,272 & \textbf{1,207} & 44 \\
Kumo Tabular & 1,238 & 1,279 & 1,124 & 44 \\
\noalign{\begingroup\color{ReportAccent!8}\hrule width\linewidth height\dimexpr\ht\csname @arstrutbox\endcsname+\dp\csname @arstrutbox\endcsname\relax\vskip-\dimexpr\ht\csname @arstrutbox\endcsname+\dp\csname @arstrutbox\endcsname\relax\endgroup}
\textbf{Causilo 1.5 Light} & 1,229 & 1,260 & 1,153 & 44 \\
LATTICE & 1,229 & 1,274 & 1,112 & 44 \\
Kumo Tabular M & 1,223 & \textbf{1,288} & 1,047 & 44 \\
Seldon & 1,211 & 1,270 & 1,053 & 44 \\
FTFM & 1,209 & 1,246 & --- & 32 \\
Seldon Mini & 1,197 & 1,241 & 1,080 & 44 \\
TabPFN-3.5 & 1,191 & 1,207 & 1,159 & 44 \\
TabOmics-8E & 1,163 & 1,200 & --- & 31 \\
\bottomrule
\end{tabular*}

\par\vspace{16pt}
\caption{\textbf{TabBioMed Elo.} Rows follow the combined ranking over 94 datasets. Classification uses its own Elo pool, and the last column counts datasets with observed predictions before imputation.}
\label{tab:tabbiomed-results}
\centering\small\renewcommand{\arraystretch}{1.10}
\begin{tabular*}{\linewidth}{@{\extracolsep{\fill}}lrrr@{}}
\toprule
\textbf{Model} & \textbf{Overall} & \textbf{Classification} & \textbf{Observed / 94} \\
\midrule
\noalign{\begingroup\color{ReportAccent!8}\hrule width\linewidth height\dimexpr\ht\csname @arstrutbox\endcsname+\dp\csname @arstrutbox\endcsname\relax\vskip-\dimexpr\ht\csname @arstrutbox\endcsname+\dp\csname @arstrutbox\endcsname\relax\endgroup}
\textbf{Causilo 1.5} & \textbf{1,516} & \textbf{1,491} & 94 \\
\noalign{\begingroup\color{ReportAccent!8}\hrule width\linewidth height\dimexpr\ht\csname @arstrutbox\endcsname+\dp\csname @arstrutbox\endcsname\relax\vskip-\dimexpr\ht\csname @arstrutbox\endcsname+\dp\csname @arstrutbox\endcsname\relax\endgroup}
\textbf{Causilo 1.5 Light} & 1,499 & 1,475 & 94 \\
Kumo Tabular & 1,424 & 1,407 & 92 \\
Kumo Tabular M & 1,370 & 1,361 & 92 \\
TabPFN-3.5 & 1,335 & 1,334 & 86 \\
Kumo Tabular S & 1,333 & 1,322 & 90 \\
TabPFN-3.5 Fast & 1,292 & 1,298 & 86 \\
RealTabPFN-2.5 (tuned) & 1,217 & 1,225 & 82 \\
RealTabPFN-2.5 (default) & 1,211 & 1,222 & 83 \\
TabPFN-2.5 (tuned) & 1,211 & 1,204 & 81 \\
\bottomrule
\end{tabular*}

\end{table}

\subsubsection{RamanBench}

RamanBench~\cite{koddenbrock2026ramanbench} evaluates prediction from Raman spectra, which record intensity across a range of wavenumbers. Classification tasks distinguish materials or biological samples, while regression tasks estimate quantities such as chemical concentrations. Neighboring measurements are strongly correlated, and useful spectral peaks can be obscured by noise and background variation. The evaluated pool contains 135 targets, with 21 classification and 114 regression tasks scored by macro-F1 and RMSE, respectively. Each spectrum is presented to Causilo as a row of numerical features, making this a test of tabular prediction on dense physical measurements.

Causilo 1.5 leads at 1,526 Elo, followed by Kumo Tabular at 1,525 and Light at 1,523 (Table~\ref{tab:raman-results}). The ordering differs between the two task types. Causilo reaches 1,506 Elo on classification against 1,469 for Kumo, and 1,538 on regression against 1,545. Light leads classification at 1,512 Elo but trails Kumo on regression at 1,534. A single estimator already provides strong spectral predictions, with further gains from ensembling on regression.

\subsubsection{TabBench-Bio}

TabBench-Bio~\cite{kreuer2026tabbenchbio} focuses on biomedical tables in which the number of features can greatly exceed the number of labeled samples. Its inputs include gene-expression and methylation profiles, metagenomic measurements, molecular fingerprints, and sequence-derived embeddings. We evaluate the Strict setting with 100 labeled training rows and at most 10,000 features across 44 targets. Macro-F1 measures classification performance and RMSE measures regression performance. Unlike spectral measurements, these features share no common physical ordering, so the benchmark tests learning from diverse biomedical representations under the same restricted sample budget.

Causilo 1.5 ranks first overall at 1,251 Elo, thirteen points ahead of Kumo Tabular (Table~\ref{tab:strict-bio}). Its clearest advantage is on the twelve regression targets, where it reaches 1,207 Elo against 1,159 for TabPFN-3.5. On classification, it scores 1,272 Elo against the leading 1,288 of Kumo Tabular M. Light places third overall at 1,229 Elo. These results show that the pretrained models remain effective when a small context must support prediction from thousands of candidate features, with the strongest relative improvement on continuous biomedical targets.

\subsubsection{TabBioMed}

TabBioMed~\cite{tabbiomed2026} broadens the comparison to 94 datasets spanning clinical records, drug discovery, genomics, transcriptomics, proteomics, metabolomics, single-cell omics, and systems biology. The datasets vary in sample count, feature width, missingness, and class balance. They include binary and multiclass classification as well as single- and multiple-target regression, evaluated using ROC-AUC, log loss, and mean squared error as appropriate. Dataset-specific splits preserve groups or molecular scaffolds where required, extending the evaluation across different sample and feature budgets.

Causilo 1.5 and Light occupy the top two positions at 1,516 and 1,499 Elo, ahead of Kumo Tabular at 1,424 (Table~\ref{tab:tabbiomed-results}). Both configurations produce results for all 94 datasets, and their lead is retained on the classification pool, where they reach 1,491 and 1,475 Elo against 1,407 for Kumo Tabular. The result therefore combines strong aggregate accuracy with complete coverage of the evaluated tasks. Across all three benchmarks, the same pretrained models transfer from spectral signals to molecular profiles and heterogeneous biomedical records without dataset-specific weight updates.

\endgroup
\setcounter{topnumber}{3}
\setcounter{bottomnumber}{1}

\section{Conclusion}
\label{sec:conclusion}

We presented Causilo 1.5, an open-weight tabular foundation model pretrained entirely on synthetic tables. Repeated column and row refinement combines column-order invariance with attention cost linear in the number of features. The same pretrained classifier and regressor lead all ten benchmark comparisons across general tabular, multimodal, and scientific prediction, with strong results across different text and image encoders. Inference-time ensembling provides a direct tradeoff between accuracy and runtime without changing model weights. We release the model weights and inference code to support further research and evaluation on diverse tabular datasets.

\section{License}
\label{sec:license}

The Causilo code is released under the Apache License 2.0.
The pretrained model weights are distributed separately under the Nums AI Model License, which permits non-commercial research, testing, evaluation, experimentation, and modification.

Commercial or production use of the model, its derivatives, or its outputs requires a separate license from Nums AI and any other relevant rights holders. A license is also required to offer the model or its derivatives as a hosted, managed, API, or SaaS service, whether paid or free.

Scholarly publication and sharing of research results, including license-compliant outputs, are permitted. Independently authored papers and outputs need not adopt the model license, but any included model components remain subject to its redistribution requirements. The full license texts govern all use and distribution. For licensing inquiries, contact
\texttt{contact@nums.world}.

\par\endgroup
\begingroup
\let\ReportBibliography\thebibliography
\renewcommand{\thebibliography}[1]{%
  \ReportBibliography{#1}%
  \setlength{\itemsep}{3.5pt plus .5pt minus .5pt}%
  \clubpenalty=250
  \widowpenalty=250
  \interlinepenalty=150
}
\clearpage
\bibliographystyle{unsrt}
\bibliography{references}
\endgroup
\appendix
\section{Contributors}
Names are listed alphabetically by family name within each group.

\subsection*{Core Model Development}
Minho Jeong, Dooho Lee, Jinmo Lee

\subsection*{Applied Research, Product, and Operations}
Minyong Cho, Yoonseop Choi, Gadisa Firisa, Jaeyoung Jang, Sangjoon Lee, Jongrak Park

\subsection*{Co-founders}
Minyong Cho, Dooho Lee, Jaemin Yoo

\end{document}